\documentclass{article}
\usepackage{spconf,amsmath,amssymb,amsfonts,amsthm}
\usepackage{algorithm}
\usepackage{algorithmic}
\usepackage{dsfont}
\usepackage{graphicx}
\usepackage{booktabs}
\usepackage{xcolor}
\usepackage[hidelinks]{hyperref}
\usepackage{cite}

\newcommand{\bbA}{\mathbf{A}}
\newcommand{\bbE}{\mathbf{E}}
\newcommand{\bbI}{\mathbf{I}}
\newcommand{\bbS}{\mathbf{S}}
\newcommand{\bbW}{\mathbf{W}}
\newcommand{\bbX}{\mathbf{X}}
\newcommand{\bbc}{\mathbf{c}}
\newcommand{\bbM}{\mathbf{M}}

\newcommand{\bbtheta}{\boldsymbol{\theta}}
\newcommand{\ccalA}{\mathcal{A}}

\newcommand{\ccalG}{\mathcal{G}}
\newcommand{\ccalL}{\mathcal{L}}
\newcommand{\reals}{\mathbb{R}}
\newcommand{\tr}{\operatorname{tr}}

\newtheorem{proposition}{Proposition}
\newtheorem{remark}{Remark}

\title{Bilevel Optimization of Acyclicity Penalties for DAG Learning}

\name{Ali Azizpour$^{\dagger}$ \qquad Gonzalo Mateos$^{\star}$ \qquad Santiago Segarra$^{\dagger}$
}
\address{$^{\dagger}$Rice University, Houston, TX, USA  \qquad $^{\star}$University of Rochester, Rochester, NY, USA}

\begin{document}
\ninept
\maketitle

\begin{abstract}
Continuous directed acyclic graph (DAG) structure learning replaces the combinatorial acyclicity constraint by a smooth, nonconvex penalty. 
The penalty's function family and hyperparameters weight closed walks of varying lengths differently, and thereby induce a broad swath of optimization geometries and failure modes. 
However, these are typically prescribed a priori rather than learned from data. 
To fully unlock this untapped potential, here we put forth a bilevel framework that treats the coefficients of an exact trace-polynomial acyclicity penalty as dataset-specific hyperparameters. An inner problem estimates a weighted adjacency matrix by penalized least squares for fixed coefficients, while an outer criterion tunes those coefficients using held-out fit, a complexity penalty, and a resampling-stability term. 
The latter measures disagreement between DAGs recovered from two independent subsamples, and we show it is an unbiased estimate of the subsampling dispersion.
Because exact acyclicity holds for every positive coefficient vector, adaptivity never alters the feasible set; only the optimization landscape changes. 
Reproducible experiments on synthetic linear structural equation models show that the learned geometry recovers the best fixed coefficient profile across the tested benchmarks. 
\end{abstract}


\section{Introduction}\label{sec:intro}

Estimating the topology of a network from nodal observations is a central problem in signal processing and machine learning \cite{mateos2019connecting,segarra2017topoid}.
In causal discovery and structure identification of Bayesian networks, the sought structure is a directed acyclic graph (DAG); see e.g.,~\cite{peters2017elements}. Accordingly, the inverse problem inherits a combinatorial acyclicity constraint and the search over DAGs is in general NP-hard~\cite{chickering1996learning,spirtes2000causation}.
NOTEARS~\cite{zheng2018notears} recasts this search as continuous optimization, by enforcing acyclicity of a weighted adjacency matrix $\bbW\in \reals^{d\times d}$ through the smooth constraint $\tr(\exp(\bbW \circ \bbW)) = d$, where $\circ$ stands for the Hadamard product and $\tr(\cdot)$ is the trace operator. This seminal work has revitalized the field; noteworthy follow-up contributions include polynomial constraints~\cite{yu2019daggnn}, neural parameterizations \cite{lachapelle2020grandag,zheng2020learning}, a log-determinant characterization in DAGMA~\cite{bello2022dagma}, learned priors~\cite{DAGPnP_Asilomar_26}, and likelihood scores with soft constraints~\cite{ng2020golem} or noise adaptivity~\cite{saboksayr2023colide}; see also~\cite{mateos2026colide} for a recent tutorial treatment.

All of these methods prescribe an acyclicity function, whether a matrix exponential~\cite{zheng2018notears}, a log-determinant~\cite{bello2022dagma}, or a fixed polynomial~\cite{wei2020dags}, rather than selecting it from data. Yet this choice is less innocuous than it appears.
Indeed, these functions are all weighted aggregates of closed-walk counts, and they differ only in how much weight they place on walks of each length. For a \emph{non-negative} adjacency matrix $\bbA \geq 0$, $\tr(\bbA^p)$ equals the total weight of closed walks of length $p$, and workhorse exact acyclicity characterizations aggregate $\{\tr(\bbA^p)\}_p$ using specific coefficients $c_p$. For instance, the matrix exponential discounts length-$p$ walks by $1/p!$, thus practically ignoring long ones. DAGMA's log-determinant admits an expansion with coefficients $1/p$ on its domain~\cite{bello2022dagma}, a more graceful decay. Interestingly, the flat weighting $c_p \propto 1$ adopted in~\cite{zhang2022tmpi} was shown to alleviate the vanishing gradients induced by rapidly decaying coefficients.
Which weighting is best plausibly depends on the dataset, and this matters in practice because continuous DAG learners are known to be sensitive to thresholding, sparsity, standardization, and optimization details~\cite{ng2024sober,reisach2021beware,mateos2026colide}. A fixed universal choice is then a compromise, and we contend that there is room for improvement by pursuing an adaptive, data-driven alternative.

This paper introduces \emph{instance-adaptive acyclicity tuning} (AAT-DAG), a framework to customize the acyclicity geometry for the dataset at hand. For a graph with $d$ nodes, we consider the parametric family $h_{\bbtheta}(\bbA) = \sum_{p=1}^{d} c_p(\bbtheta) \tr(\bbA^p)$, with positive coefficients $c_p(\bbtheta)>0$. The zero level set of such trace polynomials is known to characterize acyclicity exactly whenever the coefficients are positive~\cite{wei2020dags}. Our departure is to stop treating those coefficients as a modeling choice (akin to handcrafted features), and instead learn them from data in a principled way. Since exact acyclicity holds for every admissible $\bbtheta$, adaptivity never sacrifices correctness of the constraint $h_{\bbtheta}(\bbA) =0$. Only the penalty landscape away from the feasible set (hence, the solver trajectory) can change with $\bbtheta$. We accordingly treat $\bbtheta$ as a hyperparameter selected by a novel bilevel program whose outer criterion combines validation fit, a two-view stability surrogate (inspired by stability selection \cite{meinshausen2010stability,liu2010stars}), and a complexity penalty. We adopt a parameterization of $c_p(\bbtheta)$ where the outer variable $\bbtheta$ is two dimensional, so the upper-level problem is amenable to exhaustive grid search~\cite{franceschi2018bilevel}. 
These hyperparameters shape the acyclicity geometry itself, and we empirically show that data-driven weighting of different walk lengths can help when tuning a scalar edge-sparsity regularization parameter alone does not.

Our significant contributions to DAG structure learning are as follows. (i) We recast the exact trace-polynomial acyclicity family as a \emph{learnable} object, whose coefficients form a low-dimensional hyperparameter, and show that the coefficient signatures of NOTEARS, DAGMA, and the flat constraints are subsumed as truncated, normalized instances (Section~\ref{sec:family}).
(ii) We formulate instance-adaptive coefficient selection as a bilevel program and show that its economical two-view stability surrogate is unbiased for the subsampling dispersion of the recovered graph (Section~\ref{sec:bilevel}). (iii) Controlled experiments on synthetic linear structural equation models (SEMs) demonstrate that AAT-DAG recovers the best fixed profile within seed-level noise on every benchmark, sharply outperforms the factorial profile, remains competitive with tuned NOTEARS and DAGMA, and selects coefficients that differ across the tested regimes (Section~\ref{sec:experiments}).\vspace{2pt}

\noindent\textbf{Notation.} $\circ$ denotes Hadamard product, $\tr(\cdot)$ the trace operator, $\|\cdot\|_F$ the Frobenius norm, $\bbI$ the identity matrix, $\mathds{1}(\cdot)$ the indicator, and $\sigma(x) = 1/(1+e^{-x})$ the logistic function. Bold upper (lower) case letters denote matrices (vectors), with non-bold entries ($W_{ij}$ is the $(i,j)$ entry of $\bbW$); $\bbM \geq 0$ is understood entrywise and $\|\bbM\|_1 = \sum_{i,j} |M_{ij}|$ stands for the entrywise $\ell_1$ norm.

\section{Parametric acyclicity penalty}\label{sec:family}

Consider $d \geq 2$ variables related through a linear SEM; see e.g.,~\cite{peters2017elements}. Collecting $n$ observations in $\bbX \in \reals^{n \times d}$, the model postulates
\begin{equation}\label{eq:sem}
\bbX = \bbX \bbW + \bbE,
\end{equation}
where $W_{ij} \neq 0$ encodes a directed edge $i \to j$ of the DAG $\ccalG$,
and $\bbE$ collects independent zero-mean exogenous noises. Given $\bbX$ adhering to \eqref{eq:sem}, the goal is to recover $\bbW\in\reals^{d\times d}$. Our novel approach builds on recent continuous-optimization advances for DAG structure learning~\cite{zheng2018notears,bello2022dagma,ng2020golem,saboksayr2023colide}. Generically, these advocate solving the constrained problem
\begin{equation}\label{eq:score_min}
\min_{\bbW}\: L(\bbW;\bbX)\quad \text{s.t.} \quad h(\bbW) = 0,
\end{equation}
where the loss $L(\bbW;\bbX)$ encourages data fidelity and the acyclicity function $h(\bbW)$ vanishes if and only if $\bbW$ is the adjacency matrix of a DAG. Since sparsity is a cardinal property of most real-world graphs, for linear SEMs one typically adopts $L(\bbW;\bbX) = \tfrac{1}{2n}\| \bbX - \bbX\bbW  \|_{F}^2 + \lambda \| \bbW \|_1$, where $\lambda\geq 0$ is a tuning parameter that controls edge sparsity. This loss will be our choice as well; see \eqref{eq:innerobj}.\vspace{2pt}

\noindent \textbf{Positive trace-polynomial acyclicity families.} On the nonnegative surrogate $\bbA(\bbW) = \bbW \circ \bbW$, we define the acyclicity penalty family
\begin{equation}\label{eq:htheta}
h_{\bbtheta}(\bbA) := \sum_{p=1}^{d} c_p(\bbtheta)\, \tr(\bbA^p), \qquad c_p(\bbtheta) > 0,
\end{equation}
where $\bbtheta$ parameterizes the coefficient vector $\bbc(\bbtheta)$, and $h_{\bbc}$ denotes \eqref{eq:htheta} with a fixed vector $\bbc$ (so $h_{\bbtheta} = h_{\bbc(\bbtheta)}$). The sum stops at $p = d$ by virtue of the Cayley-Hamilton theorem. Intuitively, closed walks longer than $d$ are detected by shorter ones.

Trace polynomials with positive coefficients are known to characterize acyclicity exactly. Concretely, let $\ccalG(\bbA)$ be the graph with an edge $i \to j$ whenever $A_{ij} > 0$. For any $\bbA \geq 0$ and any $c_p > 0$, $p \in \{1, \ldots, d\}$, one has $h_{\bbc}(\bbA) \geq 0$, with $h_{\bbc}(\bbA) = 0$ if and only if $\ccalG(\bbA)$ is a DAG~\cite[Thm.~1]{wei2020dags}. 
Indeed,  $[\bbA^p]_{ii}$ sums the nonnegative weight products of closed walks of length $p$ at node $i$, so every trace is nonnegative and vanishes when $\ccalG(\bbA)$ is acyclic. Conversely, if $\ccalG(\bbA)$ is cyclic, it contains a simple directed cycle of some length $1 \leq \ell \leq d$, whose strictly positive weight product contributes to $\tr(\bbA^{\ell})$. Since $c_\ell(\bbtheta)>0$, this implies $h_{\bbtheta}(\bbA)>0$.
\begin{remark}[Feasible-set invariance]\label{rem:invariance}
\normalfont Exactness holds for \emph{every} admissible $\bbtheta$, hence the zero level set of $h_{\bbtheta}$ remains invariant provided $c_p(\bbtheta) > 0$. Adaptivity therefore does not trade correctness for performance. The coefficients reshape the constraint \emph{function}, never the constraint \emph{set}. This is crucial for the bilevel program of Section~\ref{sec:bilevel}, where $\bbtheta$ is selected from data without hindering the intented penalty role of $h_{\bbtheta}$.
\end{remark}

The NOTEARS coefficients $c_p \propto 1/p!$, the log-determinant coefficients $c_p \propto 1/p$ arising with DAGMA, and the flat coefficients $c_p \propto 1$ of~\cite{zhang2022tmpi} all yield members of the family once truncated to $p \leq d$ and normalized.
The sense of this correspondence deserves attention and thus a couple of terminology clarifications are in order. Indeed, the matrix exponential in NOTEARS and DAGMA's log-determinant are infinite series, so these truncated, normalized analogues share the coefficient signature and the acyclic zero set of their namesakes but are different functions away from said zero level set. Whenever we write ``fixed $1/p!$'', ``fixed $1/p$'', or generically ``fixed profiles'' in the sequel, we mean the finite analogues. Moreover, $c_p$ in \eqref{eq:htheta} weights closed \emph{walks}, not simple cycles. A short cycle traversed repeatedly contributes at every multiple of its length.
\begin{remark}[Scale ambiguity]\label{rem:scale}
\normalfont Linearity of \eqref{eq:htheta} in $\bbc$ implies $h_{a\bbc} = a\, h_{\bbc}$, for $a > 0$. 
Thus, the constraint $h_{\bbc} = 0$ is invariant to positive rescaling of $\bbc$, so only the direction of $\bbc$ is identifiable. 
We therefore normalize $\sum_{p=1}^{d} c_p(\bbtheta) = 1$ in what follows.
\end{remark}
\noindent \textbf{Low-dimensional parameterization.} Our default parameterization is the normalized \emph{log-linear power family}
\begin{equation}\label{eq:coeffs}
c_p(\eta, \gamma) = \frac{\exp(\eta\, p/d)\, p^{-\gamma}}{\sum_{q=1}^{d} \exp(\eta\, q/d)\, q^{-\gamma}},
\end{equation}
with $\bbtheta := [\eta, \gamma]^\top \in \Theta := [\eta_{\min}, \eta_{\max}] \times [0, \gamma_{\max}]$. The role of $\eta$ is to tilt mass toward long ($\eta > 0$) or short ($\eta < 0$) closed walks, while $\gamma$ superimposes a polynomial decay. Setting $(\eta, \gamma) = (0, 0)$ recovers the flat profile of \cite{zhang2022tmpi} and $(\eta, \gamma) = (0, 1)$ boils down to a log-determinant-like profile. The factorial decay falls outside the family at the dimensions considered, an exclusion that we accept since our experiments indicate that such extreme decay is rarely favored. Richer parameterizations are prone to outer-level overfitting, which motivates the chosen low-dimensional $\bbtheta$ in \eqref{eq:coeffs}.

Although all coefficient profiles share the same acyclic zero level set, they differ in the optimization landscape away from feasibility. Using
$\nabla_{\bbA}\tr(\bbA^p)=p(\bbA^{p-1})^\top$, we have the closed-form gradient
\begin{equation}\label{eq:gradhtheta}
\nabla_{\bbW} h_{\bbtheta}(\bbA(\bbW))
=
2\bbW\circ
\left(
\sum_{p=1}^{d}
p\,c_p(\bbtheta)(\bbA^{p-1})^\top
\right).
\end{equation}
Consider the entry of \eqref{eq:gradhtheta} associated with the edge $i \to j$. The factor $[\bbA^{p-1}]_{ji}$ collects all length-$(p-1)$ walks from $j$ back to $i$, each of which closes a length-$p$ closed walk through the edge $i \to j$.
The gradient thus pushes down on $W_{ij}$ in proportion to $\sum_{p} p\,c_p [\bbA^{p-1}]_{ji}$, so it is the products $p\,c_p$, rather than the coefficients $c_p$ themselves, that set how strongly closed walks of each length are penalized during optimization.
The factorial, log-determinant and flat
profiles thus give $p c_p \propto 1/(p-1)!$, $1$ and $p$ respectively, whereas
\eqref{eq:coeffs} yields
$p c_p(\eta,\gamma)\propto \exp(\eta p/d)\,p^{1-\gamma}$. Apparently, $\eta$ and $\gamma$
directly control the emphasis on short versus long closed walks during optimization; the subject dealt with next.

\section{Instance-adaptive bilevel tuning}\label{sec:bilevel}

Consider splitting the rows of $\bbX$ (i.e., the observations) into disjoint training, validation, and test blocks.
The test block is reserved exclusively to assess performance during evaluation.
We cast coefficient selection as the \emph{bilevel} program
\begin{equation}\label{eq:bilevel}
\hat\bbtheta \in \arg\min_{\bbtheta \in \Theta}\; F(\bbtheta)
\;\;\; \text{s.t.} \;\;\;
\bbW(\bbtheta) = \ccalA\big(\bbX_{\mathrm{tr}}; \bbtheta\big),
\end{equation}
where the lower-level solver map $\ccalA$ returns an approximate solution of the inner problem \eqref{eq:innerobj} induced by $\bbtheta$. The outer objective
$F$ scores $\bbW(\bbtheta)$ using validation data $\bbX_{\mathrm{val}}$ the inner fit never sees, subject to the
box constraint $\bbtheta\in\Theta$. We specify the two levels in turn.\vspace{2pt}

\noindent\textbf{Inner problem.} For fixed $\bbtheta$, we fit a weighted adjacency matrix $\bbW$ by $\ell_1$-penalized least squares (LS) under the induced acyclicity constraint [cf. \eqref{eq:score_min}],
\begin{equation}\label{eq:innerobj}
\min_{\bbW}\;  L(\bbW;\bbX_{\mathrm{tr}})
\quad \text{s.t.} \quad h_{\bbtheta}\big(\bbA(\bbW)\big) = 0.
\end{equation}

Going back to Remark~\ref{rem:invariance}, for every $\bbtheta$ the feasible set of \eqref{eq:innerobj} coincides with the set of matrices whose support is a DAG. The coefficients therefore influence the DAG estimate only through the trajectory of the nonconvex solver used to approach feasibility.\vspace{2pt}

\noindent\textbf{Outer problem.} Validation fit alone can be a poor proxy for structural quality. This single objective can lean towards denser graphs whose extra edges marginally improve LS fit, and cannot distinguish among structures that induce similar predictive distributions \cite{verma1990equivalence,ng2024sober}. We therefore score candidate DAGs using a composite criterion.

Let $\bbX^{(1)}_{\mathrm{tr}}, \bbX^{(2)}_{\mathrm{tr}}$ be two views of the training rows subsampled at fraction $\rho$. Recall the solver map $\ccalA$, such that $\bbW^{(v)} = \ccalA(\bbX^{(v)}_{\mathrm{tr}}; \bbtheta)$ is the (possibly approximate) solution to the inner-problem \eqref{eq:innerobj} with data $\bbX^{(v)}_{\mathrm{tr}}$, for $v \in \{0, 1, 2\}$ and where $\bbX^{(0)}_{\mathrm{tr}} = \bbX_{\mathrm{tr}}$ is the full training block.
Moreover, define the soft support with sharpness $\kappa$
\begin{equation}
[\bbS_\tau(\bbW)]_{ij} = \left\{\begin{array}{cc} \sigma\left(\kappa\left(\sqrt{W_{ij}^2 + \varepsilon} - \tau\right)\right),& i \neq j\\
0, & \textrm{otherwise}\end{array}\right.,
\end{equation}
a differentiable relaxation of the hard-thresholded edge indicator $\mathds{1}(|W_{ij}| > \tau)$. As an outer multi-objective criterion we propose
\begin{align}\label{eq:outer}
F(\bbtheta) = \ccalL_{\mathrm{val}}\big(\bbW^{(0)}\big)
&+ \frac{\beta}{d(d-1)} \big\| \bbS_\tau(\bbW^{(1)}) - \bbS_\tau(\bbW^{(2)}) \big\|_F^2 \nonumber\\
&+ \frac{\xi}{d(d-1)} \big\| \bbS_\tau(\bbW^{(0)}) \big\|_1,
\end{align}
where $\ccalL_{\mathrm{val}}(\bbW) = \frac{1}{2 n_{\mathrm{val}}} \| \bbX_{\mathrm{val}} - \bbX_{\mathrm{val}} \bbW \|_F^2$ and $\beta, \xi \geq 0$, completing the specification of \eqref{eq:bilevel}.
The second summand in \eqref{eq:outer} is a stability term measuring how much the estimated support fluctuates under view resampling. Stability selection and StARS~\cite{meinshausen2010stability,liu2010stars} assess this by refitting on many views from the training set, which here would entail one inner solve per subsample for every candidate $\bbtheta$. We instead compare a single pair of perturbed solutions, so one outer evaluation costs only $V + 1$ inner solves, with $V = 2$ views already sufficient. The next result shows this economy costs no bias.

\begin{proposition}\label{prop:stab}
Fix $\bbtheta$ and condition on $\bbX_{\mathrm{tr}}$. Let the soft support of the solver-map output on view $\bbX^{(v)}_{\mathrm{tr}}$ be $\bbS(\bbX^{(v)}_{\mathrm{tr}}) = \bbS_\tau(\ccalA(\bbX^{(v)}_{\mathrm{tr}}; \bbtheta))$, with views generated as i.i.d.\ uniform subsamples from $\bbX_{\mathrm{tr}}$. Define the subsampling dispersion $R(\bbtheta) = 2 \sum_{i \neq j} \operatorname{var}( [\bbS(\bbX^{(v)}_{\mathrm{tr}})]_{ij} )$. Then $\hat{R} = \| \bbS(\bbX^{(1)}_{\mathrm{tr}}) - \bbS(\bbX^{(2)}_{\mathrm{tr}}) \|_F^2$ satisfies $\mathbb{E}[\hat{R}] = R(\bbtheta)$.
Moreover, for every integer $V \geq 2$, the $V$-view statistic $\hat{R}_V = \binom{V}{2}^{-1} \sum_{u < v} \|\bbS(\bbX^{(u)}_{\mathrm{tr}}) - \bbS(\bbX^{(v)}_{\mathrm{tr}})\|_F^2$ is also unbiased for $R(\bbtheta)$, with
\begin{equation}\label{eq:concentration}
\Pr\Big( \big| \hat{R}_V - R(\bbtheta) \big| \geq t\, d(d-1) \Big) \leq 2 \exp\big( -2 \lfloor V/2 \rfloor\, t^2 \big)
\end{equation}
for every $t > 0$.
\end{proposition}

\noindent \emph{Proof:} Conditionally on $\bbX_{\mathrm{tr}}$, $\bbS(\bbX^{(1)}_{\mathrm{tr}})$ and $\bbS(\bbX^{(2)}_{\mathrm{tr}})$ are i.i.d.\ random matrices. For i.i.d.\ real $X, Y$ with finite second moment, $\mathbb{E}[(X-Y)^2] = 2\operatorname{var}(X)$; applying this entrywise and summing over $i \neq j$ gives $\mathbb{E}[\hat R] = R(\bbtheta)$. The statistic $\hat{R}_V$ averages identically distributed pair kernels, so unbiasedness follows by linearity. Each off-diagonal entry of $\bbS$ lies in $(0, 1)$ and the diagonal is zero, so the kernel is bounded in an interval of length $d(d-1)$, and \eqref{eq:concentration} is Hoeffding's inequality for bounded kernels \cite[Sec.~5]{hoeffding1963probability}. \hfill$\blacksquare$\vspace{2pt}

Three remarks regarding the outer objective~\eqref{eq:outer} are now in order. First, $R(\bbtheta)$ is a dispersion, not an error. A systematically wrong but reproducible DAG has small $R$, which is why \eqref{eq:outer} retains the validation loss $\ccalL_{\mathrm{val}}(\bbW)$, while the $\ell_1$ complexity term counteracts the densifying pull of LS validation fit.
Second, the stability term can be replaced by the more general $V$-view statistic $\hat{R}_V$, at the expense of increased computational cost. Third, the terms are not on a common scale (validation loss grows with $d$, the structural terms are normalized to $O(1)$), a calibration issue we return to in Section~\ref{sec:experiments}.

\begin{algorithm}[t]
\caption{AAT-DAG}
\label{alg:aat}
\begin{algorithmic}[1]
\REQUIRE splits $\bbX_{\mathrm{tr}}, \bbX_{\mathrm{val}}$; candidate grid $\Theta$; weights $\lambda, \beta, \xi$; soft-support parameters $\tau, \kappa$; subsample fraction $\rho$; nr. of views $V$
\STATE draw views $\bbX^{(1)}_{\mathrm{tr}}, \ldots, \bbX^{(V)}_{\mathrm{tr}}$, each $\rho\,n_{\mathrm{tr}}$ training rows sampled without replacement
\FOR{$\bbtheta \in \Theta$}
\STATE $\bbW^{(0)} \leftarrow \ccalA(\bbX_{\mathrm{tr}}; \bbtheta)$ and $\bbW^{(v)} \leftarrow \ccalA(\bbX^{(v)}_{\mathrm{tr}}; \bbtheta)$
\STATE $F(\bbtheta) \leftarrow \ccalL_{\mathrm{val}}(\bbW^{(0)}) + \frac{\beta}{d(d-1)} \hat{R}_V + \frac{\xi}{d(d-1)} \|\bbS_\tau(\bbW^{(0)})\|_1$
\ENDFOR
\STATE $\hat\bbtheta \leftarrow \arg\min_{\bbtheta \in \Theta} F(\bbtheta)$
\STATE $\bbW \leftarrow \ccalA([\bbX_{\mathrm{tr}}, \bbX_{\mathrm{val}}]; \hat\bbtheta)$
\STATE $\hat{W}_{ij} \leftarrow \mathds{1}(|W_{ij}| > \tau)$; while $\hat{\mathbf{W}}$ contains a cycle, remove the weakest edge (smallest $|W_{ij}|$) on a detected cycle
\RETURN DAG estimate $\hat{\mathbf{W}}$, selected coefficients $\hat\bbtheta$
\end{algorithmic}
\end{algorithm}

Algorithm~\ref{alg:aat} summarizes the proposed AAT-DAG method.
The solver map $\ccalA$ is an augmented-Lagrangian scheme mirroring the NOTEARS solver \cite{zheng2018notears}, with $h_{\bbtheta}$ in place of the matrix exponential.
The final cycle cleanup (Algorithm~\ref{alg:aat}-Step 8) is a heuristic shared by many thresholded continuous DAG learners.
In terms of computational complexity, evaluating $h_{\bbtheta}$ and its gradient requires the powers $\bbA^2, \ldots, \bbA^d$, i.e., $O(d^4)$ per inner gradient step, a factor $d$ above the NOTEARS exponential. Truncating the sum at $p \leq P$ yields $O(P d^3)$ at the price of exactness only for cycles up to length $P$ \cite{zhang2022tmpi}, a tradeoff not needed at the tested sizes in the ensuing experiments.

\section{Numerical experiments}\label{sec:experiments}

\noindent\textbf{Setup.}\footnote{Code: \url{https://github.com/aliaaz99/AAT-DAG}.}  DAGs are drawn from the Erd\H{o}s--R\'enyi ensemble with expected $2d$ edges (ER2) and the scale-free ensemble with attachment degree $4$ (SF4); edge weights are uniform on $\pm[0.5, 2]$. We generate  $n = 10d$ samples from model \eqref{eq:sem} with unit-variance Gaussian exogenous noises. Rows of $\bbX$ are split 60/20/20.
We focus on $d = 20$ and report $5$ seeds per cell (mean $\pm$ standard deviation).
AAT-DAG uses \eqref{eq:coeffs} over the box $\Theta = [-4, 4] \times [0, 3]$, discretized as $\eta \in \{-4, -2, 0, 2, 4\}$ and $\gamma \in \{0, 1, 2, 3\}$ (20 candidates), with $\lambda = 0.05$, $\beta = 2$, $\xi = 0.05$, $\tau = 0.3$, $\kappa = 20$, $\rho = 0.8$, and $V = 3$ views. Fixed-profile controls run the identical inner solver and extraction with frozen templates $c_p \propto 1/p!$, $1/p$, and $1$, so gaps to AAT-DAG reflect the effect of adapting the coefficients.

External baselines are the official NOTEARS \cite{zheng2018notears} and DAGMA \cite{bello2022dagma} implementations with their sparsity weight tuned per dataset over $\{0.005, 0.01, 0.02, 0.05, 0.1, 0.2\}$.
All estimates are thresholded at $\tau = 0.3$ and cycle-cleaned identically. We consider three figures of merit:
i)~structural error via structural Hamming distance (SHD, reversed edges counting once) on the thresholded, cleaned support;
ii)~predictive quality using test MSE of the unthresholded weighted estimate; and
iii)~reliability via StARS-type instability, the mean edgewise $\pi_{ij}(1 - \pi_{ij})$ of empirical edge frequencies over $B = 10$ refits on $80\%$ subsamples at frozen hyperparameters~\cite{liu2010stars}. \vspace{2pt}

\begin{table}[t]
\caption{SHD at $d = 20$ (mean $\pm$ std over 5 seeds; lower is better). Bold marks the best method \emph{within the trace-polynomial family}, ties bolded jointly; the external DAGMA baseline is stronger on SF4. The lower block reports ablation performance for control.}
\label{tab:main}
\centering
\small
\setlength{\tabcolsep}{5pt}
\begin{tabular}{lcc}
\toprule
Method & ER2 & SF4 \\
\midrule
NOTEARS & 3.4 $\pm$ 4.5 & 21.8 $\pm$ 16.4 \\
DAGMA & 0.6 $\pm$ 0.5 & 16.2 $\pm$ 7.6 \\
\midrule
Fixed $1/p!$ & 4.4 $\pm$ 3.8 & 36.2 $\pm$ 8.8 \\
Fixed $1/p$ & 0.8 $\pm$ 0.4 & 24.4 $\pm$ 5.1 \\
Fixed $1$ & \textbf{0.6} $\pm$ 0.5 & 25.2 $\pm$ 6.1 \\
AAT-DAG & \textbf{0.6} $\pm$ 0.5 & \textbf{23.0} $\pm$ 6.2 \\
\midrule
Tuned $\lambda$, fixed $1/p!$ & 4.6 $\pm$ 4.8 & 27.8 $\pm$ 11.0 \\
Tuned $\lambda$, fixed $1/p$ & 0.8 $\pm$ 0.4 & 28.4 $\pm$ 8.4 \\
Tuned $\lambda$, fixed $1$ & 0.6 $\pm$ 0.5 & 30.2 $\pm$ 6.8 \\
AAT-DAG, stab only (val wt.\ $0$) & 0.6 $\pm$ 0.5 & 27.4 $\pm$ 6.1 \\
\bottomrule
\end{tabular}
\end{table}

\noindent\textbf{Structural accuracy and controls.} Table~\ref{tab:main} reports SHD for AAT-DAG, the fixed-profile variants, the external baselines, and the selection controls. Three noteworthy findings emerge. First, the coefficient profile is decisive among trace-polynomial methods. Notice how the factorial profile (the signature of the NOTEARS exponential) is the weakest member on both ensembles ($4.4$ on ER2 and $36.2$ on SF4), whereas the flatter profiles are far stronger. Second, AAT-DAG recovers the best fixed profile within seed-level noise without knowing it in advance. We find it ties the flat profile seed by seed on ER2 and is the strongest trace-polynomial method on SF4, where it beats the flat profile on four of five seeds. Third, there is no universal dominance. DAGMA ties AAT-DAG on ER2 ($0.6$) and outperforms every trace-polynomial method on SF4 ($16.2$ vs.\ $23.0$). Thus, AAT-DAG removes coefficient choice as a liability within its family while remaining competitive with strong external baselines.

The controls indicate that the gain does not reduce to ordinary sparsity tuning or discrete template selection. With the factorial profile frozen, tuning $\lambda$ over $20$ log-spaced values in $[10^{-2.5},10^{-0.3}]$ leaves ER2 essentially unchanged ($4.6$ vs.\ $4.4$ untuned) and reaches $27.8$ on SF4, still lagging behind AAT-DAG.
Extending the control to the two strong templates sharpens the picture. In fact,  tuning
$\lambda$ under the same criterion \emph{degrades} both on SF4 ($28.4$ and $30.2$), selecting $\hat\lambda$ five to fifteen times below the fixed default
on four of five seeds and returning over-dense fits.
This is the densifying pull of validation fit anticipated in
Section~\ref{sec:bilevel}. Because $\bbtheta$ has little leverage over edge density, validation-driven selection of $\bbtheta$ is benign, whereas $\lambda$ controls sparsity directly and the a-priori $\xi$ does not restrain it.
Validation fit is nonetheless essential to the $\bbtheta$-search itself, because
stability alone gives poorer SF4 structures ($27.4$ vs.\ $23.0$), not sparser
ones but structures with uniformly higher false-discovery rates.\vspace{2pt}

\begin{figure}[t]
\centering
\includegraphics[width=0.92\columnwidth]{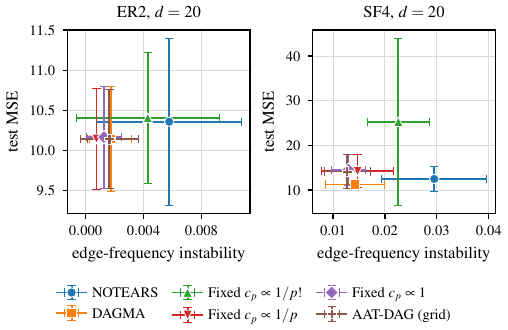}
\caption{Test MSE versus edge-frequency instability at $d = 20$ for ER2 (left) and SF4 (right); lower-left is better. AAT-DAG sits in the favorable lower-left cluster in both ensembles; the factorial profile is dominated on both axes.}
\label{fig:pareto}
\end{figure}

\noindent\textbf{Predictive quality and reliability.} Figure~\ref{fig:pareto} reports test MSE against edge-frequency instability. The Pareto view places AAT-DAG in the favorable lower-left cluster on both ensembles, together with the flat profiles and DAGMA, while the factorial profile is dominated on both axes. Edges found by flat and adaptive profiles are markedly more reproducible than those found by the factorial profile.  Instability is $0.001$--$0.002$ versus $0.004$ on ER2 and $0.013$--$0.015$ versus $0.023$ on SF4, with DAGMA comparably stable.\vspace{2pt}

\begin{figure}[t]
\centering
\includegraphics[width=0.8\columnwidth]{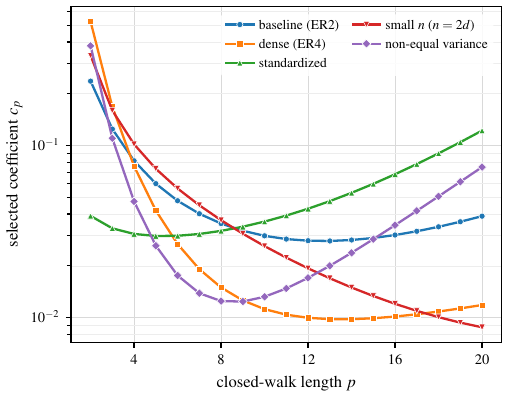}
\caption{Mean selected coefficient profiles $c_p$ versus closed-walk length $p$ (log scale) for the ER2 baseline and the four regime variants at $d = 20$. Standardized data favor flatter, long-walk profiles; dense graphs favor steep short-walk emphasis.}
\label{fig:profiles}
\end{figure}

\noindent\textbf{Selected profiles across regimes.} Figure~\ref{fig:profiles} reports the mean coefficient profiles selected at $d = 20$ in five regimes that vary one factor at a time. The selected profiles are not constant across datasets. Standardizing the columns, which erases the marginal-variance ordering that continuous learners can exploit \cite{reisach2021beware}, pushes the selection toward long-walk emphasis ($\hat\eta = 2.8 \pm 1.8$), whereas denser ER4 graphs pull it toward strong short-walk weighting ($\hat\eta = -2.4 \pm 2.6$, $\hat\gamma = 2.2 \pm 0.8$). Coefficient movement alone does not establish that adaptivity helps, so we compare accuracy within each regime. On ER4, AAT-DAG attains mean SHD $26.2$ against $31.4$--$34.4$ for the three fixed profiles.
It is marginally ahead in the standardized regime ($39.4$ vs.\ $40.8$) and ties the best fixed profile in the small-sample and non-equal-variance regimes.

\section{Conclusion}\label{sec:conclusion}

We put forth AAT-DAG, which treats the coefficients of an exact trace-polynomial acyclicity penalty as dataset-specific hyperparameters selected by a bilevel criterion combining held-out fit, resampling stability, and complexity. Exactness of the whole family means adaptivity never alters the feasible set.
Experiments indicate that the factorial geometry of NOTEARS is a poor default in the family, that no single fixed geometry is best across regimes, and that per-dataset tuning recovers the best fixed profile without foreknowledge. More broadly, the constraint machinery of continuous structure learning deserves the same data-driven care routinely applied to regularizers.

\clearpage

\section{Compliance with Ethical Standards}

This is a numerical simulation study for which no ethical approval was required.

\section{Acknowledgment}
This work was supported by the National Science Foundation (NSF) under Awards CCF-2340481 and ECCS 2231036.


\bibliographystyle{IEEEtran}
\bibliography{refs}

\end{document}